\pdfoutput=1
\documentclass[10pt,twocolumn,letterpaper]{article}

\usepackage[pagenumbers]{cvpr}

\usepackage{cuted} %< for strip environment
\usepackage{currfile} %< for \currfilebase macro
\usepackage{caption} %< for "\captionof" commands (teaser)
\usepackage{microtype}

\definecolor{cvprblue}{rgb}{0.21,0.49,0.74}
\usepackage[pagebackref,breaklinks,colorlinks,allcolors=cvprblue]{hyperref}

\title{PRISM: Progressive Initial Noise Optimization on a Spherical Manifold for Training-free Inpainting}
\makeatletter
\patchcmd{\@maketitle}{\vskip .375in}{\vskip .375in\vspace*{-33pt}}{}{\PackageError{main}{title spacing patch failed}{}}
\makeatother

\author{Jiwon Jeong \qquad Sungjoon Choi$^\dagger$\\
Korea University\\
Seoul, Korea\\
{\tt\small \{jjwon4086, sungjoonc\}@korea.ac.kr}
}

\begin{document}
\maketitle
\begin{strip}
\vspace{-36pt}
\centering
\includegraphics[width=\linewidth]{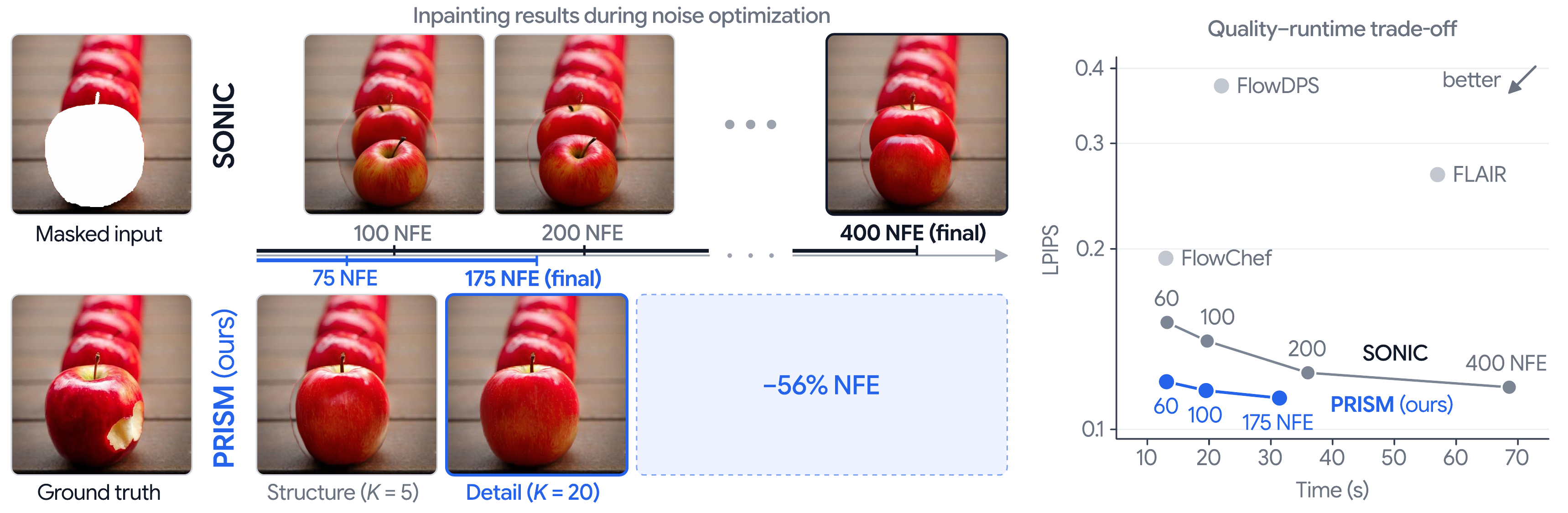}
\captionsetup{hypcap=false}
\captionof{figure}{\textbf{PRISM} improves inpainting consistency at less than half the noise-optimization cost.
\emph{Left:} inpainting results during noise optimization, from the same masked input and initial noise, at the indicated optimization cost (NFE).
SONIC~\cite{baek2026sonic} fully denoises at every update and needs 400 NFE; PRISM aligns structure at shallow depth ($K{=}5$), refines details at full depth ($K{=}20$), and finishes at 175 NFE, 56\% fewer.
\emph{Right:} LPIPS (log scale) versus total time per image on FFHQ;
numbers on the points are optimization NFE.
PRISM achieves lower LPIPS at the matched cost, and at the default setting it attains the lowest LPIPS of all methods in less than half the time of full SONIC.}
\captionsetup{hypcap=true}
\label{fig:\currfilebase}%
\end{strip}
\begingroup
\renewcommand\thefootnote{}%
\footnotetext{$^\dagger$Corresponding author}%
\endgroup
\begin{abstract}
Optimizing the initial noise of pretrained text-to-image models enables training-free inpainting with strong structural consistency, but existing approaches require full denoising trajectories at every optimization iteration, making optimization costly. We observe that Jacobian-free noise optimization primarily improves low-frequency structure, which can be captured by early partial-denoising clean estimates. Building on this insight, we propose \textbf{PRISM}, which efficiently optimizes initial noise using intermediate clean estimates, allocating shallow denoising depths to structural alignment and deeper ones to detail refinement. Since updates guided by these estimates can inflate the noise, PRISM suppresses this drift by constraining the noise to a fixed-norm manifold and projecting Adam updates in its own adaptive metric. Across three inpainting benchmarks, PRISM achieves the lowest LPIPS and FID among the evaluated training-free methods while reducing the cost of noise optimization by more than half.
\end{abstract}
\vspace*{-12pt}
\section{Introduction}
\label{sec:intro}

Pretrained text-to-image (T2I) models are strong priors for training-free inpainting \cite{avrahami2023bld,patel2025flowchef,erbach2026flair}, where the generated content must fill the missing region while remaining consistent with the observed pixels. In these models, the initial noise is more than a random seed: it largely determines the global layout of the generated image and affects its quality \cite{xu2025goodseed,guo2024initno,dahary2025bedecisive}. Inpainting is particularly sensitive to this choice, because a plausible completion must continue the structure of the observed region across the mask boundary. Initial noise optimization exploits this dependence. It adjusts the starting noise until the image generated from it agrees with the observed region \cite{ben2024dflow,wang2024dmplug}, and can then start the inpainting sampler from the adjusted noise \cite{baek2026sonic}.
This observation-aligned initialization promotes structural consistency between the generated content and the surrounding image. 

\begin{figure}[t]
  \centering
  \includegraphics[width=\columnwidth]{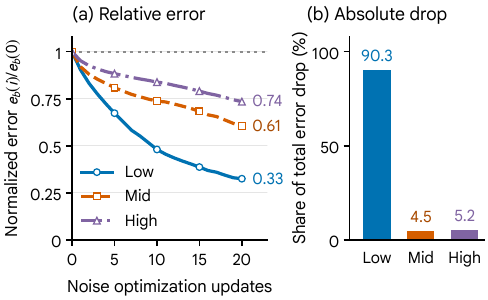}
  \caption{\textbf{Jacobian-free noise optimization reduces error mainly at low frequencies.}
  Latent mask-free reconstruction of 100 FFHQ images with Jacobian-free updates; errors are measured on full 20-step samples and averaged over images (bands defined in Sec.~\ref{sec:experimental-setup}).
  (a)~Per-band error normalized by its initial value; the low band improves most in every image.
  (b)~Each band's share (\%) of the total squared-error reduction after 20 updates.}
  \label{fig:low-frequency-at-recon}
\end{figure}

The obstacle is the cost of evaluating each noise update. Noise optimization repeatedly generates a prediction from the current noise, compares it with the observed region, and\pagebreak{} updates the noise.
D-Flow \cite{ben2024dflow} and related methods \cite{wallace2023doodl,wang2024dmplug} differentiate through the sampling trajectory, so every iteration also pays for backpropagation through the sampler. Recent works \cite{baek2026sonic,ronai2025flowopt} remove this backward cost with Jacobian-free updates, but every iteration still runs the full denoising trajectory to produce the image being compared. With $N$ updates and a $T$-step sampler, optimization alone costs $NT$ denoiser evaluations (NFE): 20 updates with 20 steps spend 400 NFE before the 20-NFE inpainting pass begins.

We ask whether every noise update needs a fully denoised image. 
Two processes advance at different scales here: the optimization iterations that update the noise and, inside each iteration, the denoising steps that turn the noise into an image. 
We call the number of denoising steps spent inside one iteration its \emph{denoising depth}, and examine what a shallow depth reveals. An observation in the frequency domain, combined with a known property of denoising, answers the question.
First, in a mask-free reconstruction diagnostic on FFHQ images, the low-frequency band shows the largest relative error reduction under Jacobian-free noise updates and accounts for about 90\% of the total squared-error reduction (Fig.~\ref{fig:low-frequency-at-recon}).
Second, denoising is known to recover low frequencies before high-frequency details \cite{ho2020ddpm,qian2024masf,falck2025fourierdiff,ren2026freqflow}: the clean latent predicted after a few denoising steps already carries much of the low-frequency content of the final sample (Fig.~\ref{fig:partial-denoising-frequency}). 
Together, the low-frequency signal that drives most of the optimization is available after a few denoising steps: not every noise update needs a fully denoised image.

\begin{figure}[t]
  \centering
  \includegraphics[width=\columnwidth]{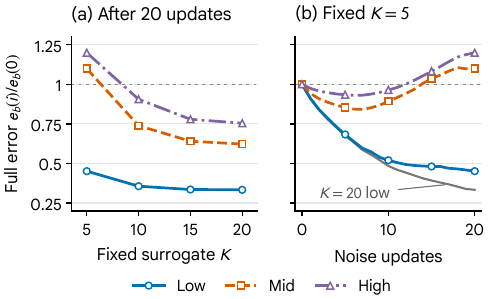}
  \caption{\textbf{Shallow fixed depths retain most low-frequency improvement.}
Reconstruction of the 100 images of Fig.~\ref{fig:low-frequency-at-recon} with norm-preserving Adam-metric updates at a fixed denoising depth $K$; errors are measured on full 20-step samples, not on the surrogates.
(a) Errors after 20 updates versus $K$: $K=5/10$ retain 82\%/97\% of the $K=20$ low-band reduction at one quarter/half the optimization NFE.
(b) At $K=5$, the low-band error keeps improving while mid/high errors rebound; gray is the $K=20$ low-band reference.}
  \label{fig:fixed-k-reconstruction}
\end{figure}

Building on these observations, we propose \textbf{PRISM} (\textbf{PR}ogressive \textbf{I}nitial noise optimization on a \textbf{S}pherical \textbf{M}anifold), which progressively increases the denoising depth used to evaluate noise updates. 
Rather than completing the trajectory at every iteration, PRISM follows a partial sampling trajectory and forms a clean estimate using the flow version of Tweedie's formula \cite{kim2025flowdps}, then measures its agreement with the observed region. 
This provides an inexpensive reconstruction surrogate during early optimization. 
A shallow depth alone, however, is not sufficient. 
When the shallow depth is fixed, low-frequency error continues to decrease throughout optimization, but the mid- and high-frequency errors rebound and eventually exceed their initial values (Fig.~\ref{fig:fixed-k-reconstruction}). 
PRISM therefore increases the depth progressively during optimization: early iterations use shallow evaluations to align the structure at low cost, and later iterations use deeper ones to refine the details. The final inpainting pass keeps its original number of sampling steps.

\begin{figure}[t]
  \centering
  \includegraphics[width=\columnwidth]{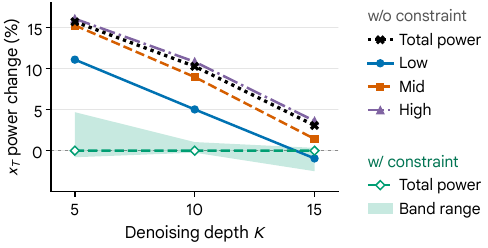}
  \caption{\textbf{Without the norm constraint, a shallow surrogate inflates the noise.}
  Power change from initialization of the optimized noise component after 20 updates at fixed denoising depth $K$ (inpainting, 100 FFHQ images).
  Without the constraint, the total power increases more at shallower depths; with it, the total power is preserved and mean bandwise changes stay within 5\% (shading: range of the three band means).}
  \label{fig:constraint-power}
\end{figure}

Shallow evaluations lower the cost but make control of the noise norm particularly important.
Without a norm constraint, noise power increases during optimization, with larger increases at shallower depths (Fig.~\ref{fig:constraint-power}), moving the starting point away from the Gaussian noise the model was trained on.
Motivated by this observation and prior work that keeps noise close to the Gaussian prior \cite{wallace2023doodl,guo2024initno,tang2024dno,shi2026mono}, PRISM performs the optimization on a fixed-norm noise manifold using norm-preserving Adam-metric updates. These updates preserve the initial norm of the optimized noise component while allowing power to redistribute across frequencies. The constrained update yields its largest relative LPIPS reduction at the shallowest evaluated depth: 4.1\% on FFHQ with 5 of 20 denoising steps (Fig.~\ref{fig:constraint-lpips}). The two components thus address complementary limitations of shallow surrogates: the progressive schedule restores the detail that a fixed shallow depth loses, while the norm constraint prevents the norm drift that shallow evaluations amplify.

PRISM modifies only the starting noise and leaves the denoising process untouched, so it can be paired with any inpainting sampler; following prior noise-optimization work \cite{baek2026sonic}, we use Blended Latent Diffusion (BLD) \cite{avrahami2023bld} throughout. With SD3.5-medium \cite{esser2024sd3} on FFHQ, DIV2K, and BrushBench, PRISM achieves the lowest LPIPS and FID among the evaluated training-free methods on all three benchmarks, while reducing optimization cost from 400 to 175 NFE and total runtime from 68.6\,s to 31.4\,s on a single RTX 5090.

Our contributions are:

\begin{itemize}
  \item \textbf{Frequency-based analysis of optimization.} We show that the improvement from Jacobian-free initial noise optimization is concentrated at low frequencies, which clean estimates from partial denoising already capture.
  \item \textbf{Efficient progressive optimization.} We introduce a progressive denoising depth schedule that spends shallow evaluations on early structural alignment and deeper ones on later refinement.
  \item \textbf{Stable constrained optimization.} We design Adam-metric constrained updates that control the noise drift caused by shallow estimates, and show improved quality and efficiency on three benchmarks.
\end{itemize}

\section{Related Work}
\label{sec:related}

\begin{figure*}[t]
  \centering
  \includegraphics[width=\linewidth]{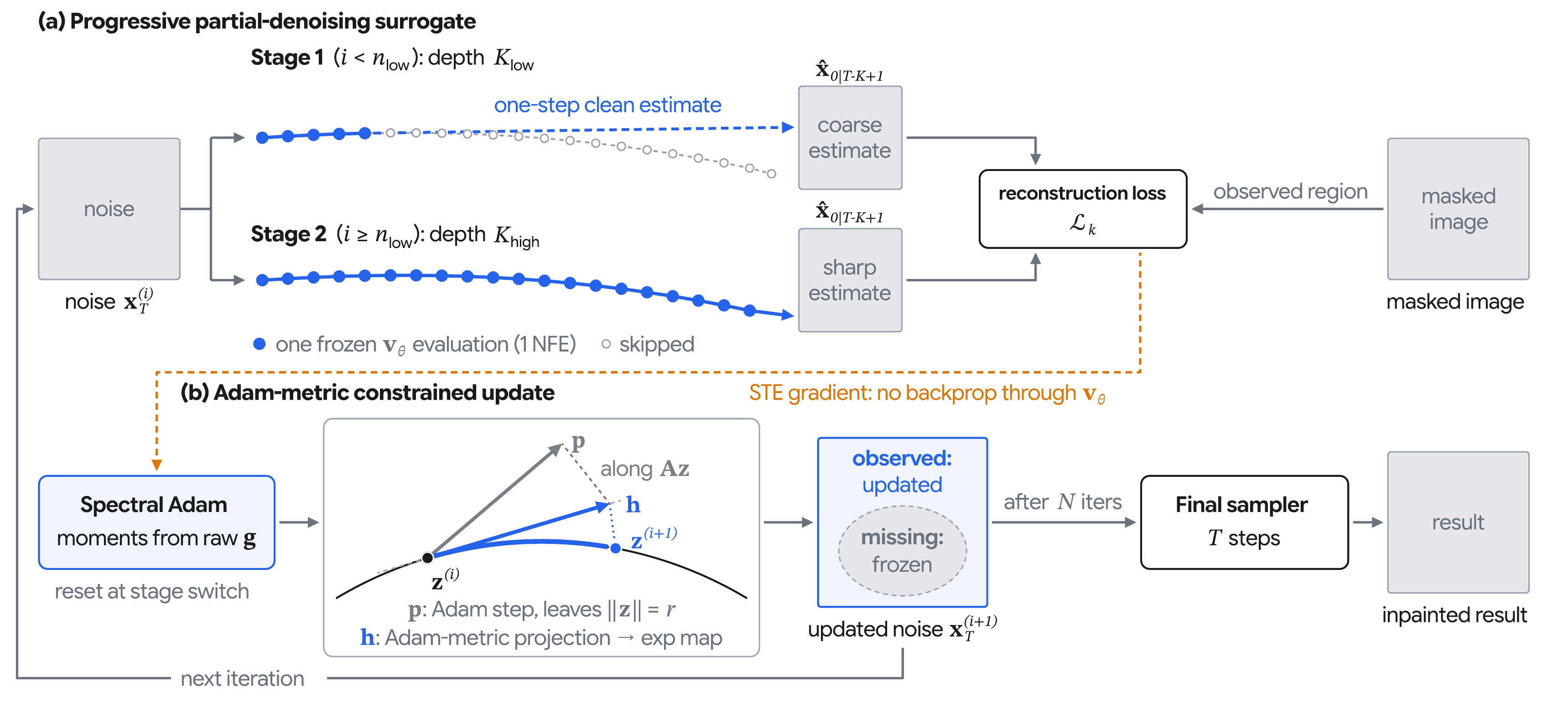}
  \caption{\textbf{Overview of PRISM.}
  (a) Each iteration evaluates the reconstruction loss on a clean estimate $\hat{\mathbf x}_{0|T-K+1}$ computed from only $K$ of the $T$ velocity evaluations; the depth is $K_{\mathrm{low}}$ for the first $n_\mathrm{low}$ iterations and $K_{\mathrm{high}}$ afterward.
  A straight-through estimator passes the gradient to the noise without backpropagating through $\mathbf v_\theta$.
  (b) The Adam step $\mathbf p$, which leaves the sphere $\|\mathbf z\|_2=r$, is projected onto the tangent space under the Adam-induced metric to give $\mathbf h$, and the exponential map returns the noise to the sphere (schematic geometry).
  Noise in the missing region stays frozen.
  The optimized noise then initializes the final $T$-step inpainting sampler.}
  \label{fig:overview}
\end{figure*}

\noindent\textbf{Training-free inpainting.}
Pretrained diffusion and flow models can inpaint without task-specific training. Blending methods replace the observed region with a noised copy of the input at every step \cite{lugmayr2022repaint,avrahami2023bld}. Guidance methods backpropagate a data-consistency loss through the denoiser \cite{chung2023dps,grechka2024gradpaint}, and variational methods optimize a variational objective under the generative prior \cite{agarwal2024vipaint,erbach2026flair}. A growing line of solvers builds on flow-based priors \cite{zhang2024ictm,martin2025pnpflow,patel2025flowchef,kim2025flowdps,askari2026lflow,erbach2026flair}, and several samplers avoid backpropagating through the denoiser altogether \cite{zheng2025lanpaint,moufad2026ding,denker2026msflow}. These methods primarily act on the intermediate states; PRISM is complementary, changing only the noise such samplers start from. 

\noindent\textbf{Initial noise and its frequency structure.}
The initial noise affects both the quality and the layout of the generated image. Image quality varies with the choice of noise \cite{xu2025goodseed,qi2024notallnoises}, and the noise determines where content appears in the image \cite{dahary2025bedecisive,li2025reliableseeds,ban2025crystalball}; for inpainting, IS-Diff \cite{lyu2026isdiff} samples the seed from the unmasked region. The low-frequency components of noise strongly influence the denoising process and the global structure of the result \cite{wu2024freeinit,z2026colorfulnoise}, and denoising recovers low-frequency content before high-frequency details \cite{qian2024masf}. We use frequency-domain reconstruction diagnostics to determine how much denoising is needed to guide initial-noise updates.

\noindent\textbf{Learned and gradient-based noise optimization.}
One way to exploit this dependence is to train a network that predicts or refines the initial noise \cite{zhou2025goldennoise,ahn2026noiserefine,eyring2025noisehypernet,vu2026inverfill}, which adds little inference cost but incurs the cost of an additional training stage. Test-time optimization instead fits the noise to each input with the model frozen. Its exact gradient requires backpropagating through the sampler \cite{wallace2023doodl,ben2024dflow,wang2024dmplug,tang2024dno}, which is reported to be impractical for large multi-step text-to-image models \cite{ronai2025flowopt,baek2026sonic}.

\noindent\textbf{Reducing the cost of backpropagation.}
One remedy shortens the differentiated path to a single denoising step or a one-step generator \cite{eyring2024reno,guo2024initno,gong2026freeinpaint,dou2025sdo}; the concurrent FLINT \cite{bang2026flint} applies such a shortcut to a truncated trajectory of fixed depth. Another is Jacobian-free: it drops the network Jacobian, giving a straight-through update with no backward pass. It has been applied at one randomly sampled timestep in iRFDS \cite{yang2025irfds}, on a one-step clean estimate in CNO \cite{kim2025cno}, and on the output of the full sampler in FlowOpt \cite{ronai2025flowopt} and SONIC \cite{baek2026sonic}, where SONIC adds Adam in the Fourier domain for inpainting. The last setting compares the generated image itself with the target, but every iteration then runs the full sampling process. Building on SONIC's spectral straight-through update, PRISM reduces this repeated forward evaluation with reconstruction surrogates of progressively increasing depth.

\noindent\textbf{Noise constraints.}
Optimized noise can drift away from the Gaussian prior. DOODL \cite{wallace2023doodl} renormalizes the noise to its initial norm after every update, and other methods regularize its statistics with soft penalties \cite{guo2024initno,eyring2024reno,tang2024dno,yang2025irfds,bang2026flint}. MoNO \cite{shi2026mono} takes Riemannian gradient steps on a fixed-norm sphere of the low-frequency noise component. PRISM also preserves the norm exactly, but on the spatially supervised component, and projects each Adam step under the Adam-induced metric, leaving power free to redistribute across frequencies.

\section{Preliminaries}

\subsection{Initial Noise Optimization for Inpainting}

Given a partially observed image, we seek an initial noise whose generated sample agrees with the observed region. The optimized noise then initializes a training-free inpainting sampler. We construct the target latent $\bar{\mathbf x}_0 \in \mathbb R^d$, where $d$ is the latent dimension, by filling each missing pixel with the color of its nearest observed pixel and encoding the filled image with a VAE \cite{baek2026sonic}. Let $\mathbf w\in[0,1]^d$ be the latent observation weight, obtained by downsampling the pixel mask to the latent resolution: $w_j=1$ on fully observed cells, $w_j=0$ on cells without observed pixels, and fractional values on cells crossing the mask boundary. The same weight is used for blending in the final sampler. All variables below are defined in latent space. The prompt and pretrained model parameters remain fixed.

Let $\mathcal D_T:\mathbb R^d\rightarrow\mathbb R^d$ denote a deterministic sampler with $T$ denoising steps. Starting from $\mathbf x_T^{(0)}\sim\mathcal N(\mathbf 0,\mathbf I)$, where the superscript $(i)$ indexes optimization iterations and the subscript denotes the denoising step, initial noise optimization minimizes the reconstruction error on the observed region:

\begin{equation}
\ell(\hat{\mathbf x}_0) = \frac{1}{d} \sum_{j=1}^{d} w_j\big(\hat x_{0,j}-\bar x_{0,j}\big)^2,
\quad
\hat{\mathbf x}_0=\mathcal D_T(\mathbf x_T).
\end{equation}

The optimization problem is

\begin{equation}
\mathbf x_T^* = \operatorname*{arg\,min}_{\mathbf x_T}
\ell\big(\mathcal D_T(\mathbf x_T)\big).
\end{equation}

\subsection{Spectral Optimization without Sampler Backpropagation}

Differentiating this objective exactly requires the sampler Jacobian $\mathbf J=\partial\mathcal D_T/\partial\mathbf x_T$:

\begin{equation}
\nabla_{\mathbf x_T}\ell(\mathcal D_T(\mathbf x_T)) = \frac{2}{d}\mathbf J^\top \left[\mathbf w\odot\big(\mathcal D_T(\mathbf x_T)-\bar{\mathbf x}_0\big)\right].
\end{equation}

To avoid backpropagating through the denoising trajectory, we use a straight-through estimator (STE) with a Fourier-coordinate parameterization \cite{baek2026sonic}:

\begin{equation}
\widetilde{\mathcal D}_T(\mathbf x_T) = \left[\mathcal D_T(\mathbf x_T)-\mathbf x_T\right]_{\mathrm{sg}} +\mathbf x_T,
\end{equation}

\noindent where $[\cdot]_{\mathrm{sg}}$ denotes stop-gradient. The forward prediction is unchanged, while the backward pass replaces the sampler Jacobian with the identity.

We represent the noise by its Fourier coefficients, $\mathbf X_T=\mathcal F(\mathbf x_T)$, and optimize these coordinates with Adam. The coordinate system determines which components receive independent adaptive scaling: in Fourier coordinates, Adam preconditions each frequency using its gradient second moment. We use a two-dimensional real FFT over the spatial dimensions of each latent channel, treating the real and imaginary parts of the stored half spectrum as separate real parameters; $\mathcal F^{-1}$ denotes the inverse real FFT.

\section{Method}
\label{sec:method}

PRISM optimizes the initial noise through reconstruction surrogates of progressively increasing denoising depth (Fig.~\ref{fig:overview}). Each iteration evaluates a partial-denoising clean estimate at a scheduled depth and applies an Adam-metric update on a spatially constrained, fixed-norm noise manifold. The optimized noise then initializes the final inpainting sampler.

\subsection{Clean Estimate from Partial Denoising}
\label{sec:clean-estimate}

Following the two observations of Sec.~\ref{sec:intro}, that Jacobian-free noise optimization mainly improves low frequencies (Fig.~\ref{fig:low-frequency-at-recon}) and that shallow denoising already recovers them (Fig.~\ref{fig:partial-denoising-frequency}), we construct the reconstruction surrogate from a prescribed number of velocity evaluations, the denoising depth $K$.

Consider noise levels $\sigma_T=1>\cdots>\sigma_0=0$. For the linear flow-matching bridge $\mathbf x_\sigma=(1-\sigma)\mathbf x_0+\sigma\boldsymbol\epsilon$, with $\boldsymbol\epsilon\sim\mathcal N(\mathbf 0,\mathbf I)$, the velocity network is trained to predict the direction $\mathrm d\mathbf x_\sigma/\mathrm d\sigma=\boldsymbol\epsilon-\mathbf x_0$. This convention yields the Tweedie-form clean estimate $\hat{\mathbf x}_0=\mathbf x-\sigma\mathbf v_\theta(\mathbf x,\sigma)$ \cite{kim2025flowdps}. We apply this relation to intermediate states of the sampling trajectory. Denote the state at noise level $\sigma_t$ by $\mathbf x_t$ and its predicted velocity by $\mathbf v_t=\mathbf v_\theta(\mathbf x_t,\sigma_t)$. An Euler step is

\begin{equation}
\mathbf x_{t-1} = \mathbf x_t+(\sigma_{t-1}-\sigma_t)\mathbf v_t.
\end{equation}

To evaluate the loss using $K$ velocity evaluations, we take $K-1$ Euler steps from $\mathbf x_T$ to $\mathbf x_{T-K+1}$, then use the $K$-th velocity prediction to estimate the clean latent:

\begin{equation}
\hat{\mathbf x}_{0|T-K+1} = \mathbf x_{T-K+1} - \sigma_{T-K+1}\mathbf v_{T-K+1}.
\end{equation}

The estimate costs $K$ NFE. With classifier-free guidance (CFG), $\mathbf v_t$ is the guided velocity (one NFE for both branches), and the estimate is Tweedie-form rather than an exact posterior mean. 
At $K=T$, the estimate is $\hat{\mathbf x}_{0|1}=\mathbf x_1-\sigma_1\mathbf v_1$, which equals the final Euler step because $\sigma_0=0$; hence $\hat{\mathbf x}_{0|1}=\mathcal D_T(\mathbf x_T)$ and the full-depth loss is recovered.

We use this clean estimate to define the optimization-time reconstruction loss, with an STE for the initial noise:

\begin{align}
\widetilde{\mathbf x}_{0|T-K+1} &= \left[\hat{\mathbf x}_{0|T-K+1}-\mathbf x_T\right]_{\mathrm{sg}} +\mathbf x_T,\\
\mathcal L_K &= \ell(\widetilde{\mathbf x}_{0|T-K+1}).
\end{align}

The backward pass supplies a straight-through gradient via the identity Jacobian, without differentiating through the partial trajectory.
A fixed $K$ requires $NK$ NFE for $N$ optimization iterations, compared with $NT$ at full depth. Even at a shallow fixed depth, the surrogate supports low-frequency reconstruction (Fig.~\ref{fig:fixed-k-reconstruction}).
In inpainting, a fixed $K=T/2$ matches the LPIPS of full-depth optimization at half the cost but yields a higher FID (Table~\ref{tab:nfe-sweep}).

\subsection{Progressive Denoising Depth}
\label{sec:progressive-depth}

A shallow depth alone is not sufficient: at fixed $K=5$, the mid- and high-band errors rebound even with norm-preserving updates (Fig.~\ref{fig:fixed-k-reconstruction}b).
We therefore increase the denoising depth during optimization, so that later iterations evaluate the loss on deeper clean estimates.

For $N$ iterations indexed by $i=0,\ldots,N-1$, we use a two-stage schedule with $1\le K_{\mathrm{low}}<K_{\mathrm{high}}\le T$ and a transition after $n_{\mathrm{low}}$ updates:

\begin{align}
k_i &=
\begin{cases}
K_{\mathrm{low}}, & 0\le i<n_{\mathrm{low}},\\
K_{\mathrm{high}}, & n_{\mathrm{low}}\le i<N.
\end{cases}
\\
C_{\mathrm{opt}} &= n_{\mathrm{low}}K_{\mathrm{low}}+(N-n_{\mathrm{low}})K_{\mathrm{high}}.
\end{align}

The loss at iteration $i$ is $\mathcal L_{k_i}$. The schedule allocates inexpensive evaluations to the early structural updates and reserves deeper ones for subsequent refinement. The cost $C_{\mathrm{opt}}$ counts only noise optimization; the final inpainting sampler retains its prescribed number of sampling steps.

At the stage transition, we keep the current noise and reset Adam's first moment, second moment, and step counter, so that moments estimated at the shallower depth are discarded. Because the first update after a reset approaches a sign step and can change the update magnitude abruptly, we use two stages to limit such restarts to one.

\begin{figure*}[t]
  \centering
  \includegraphics[width=\linewidth]{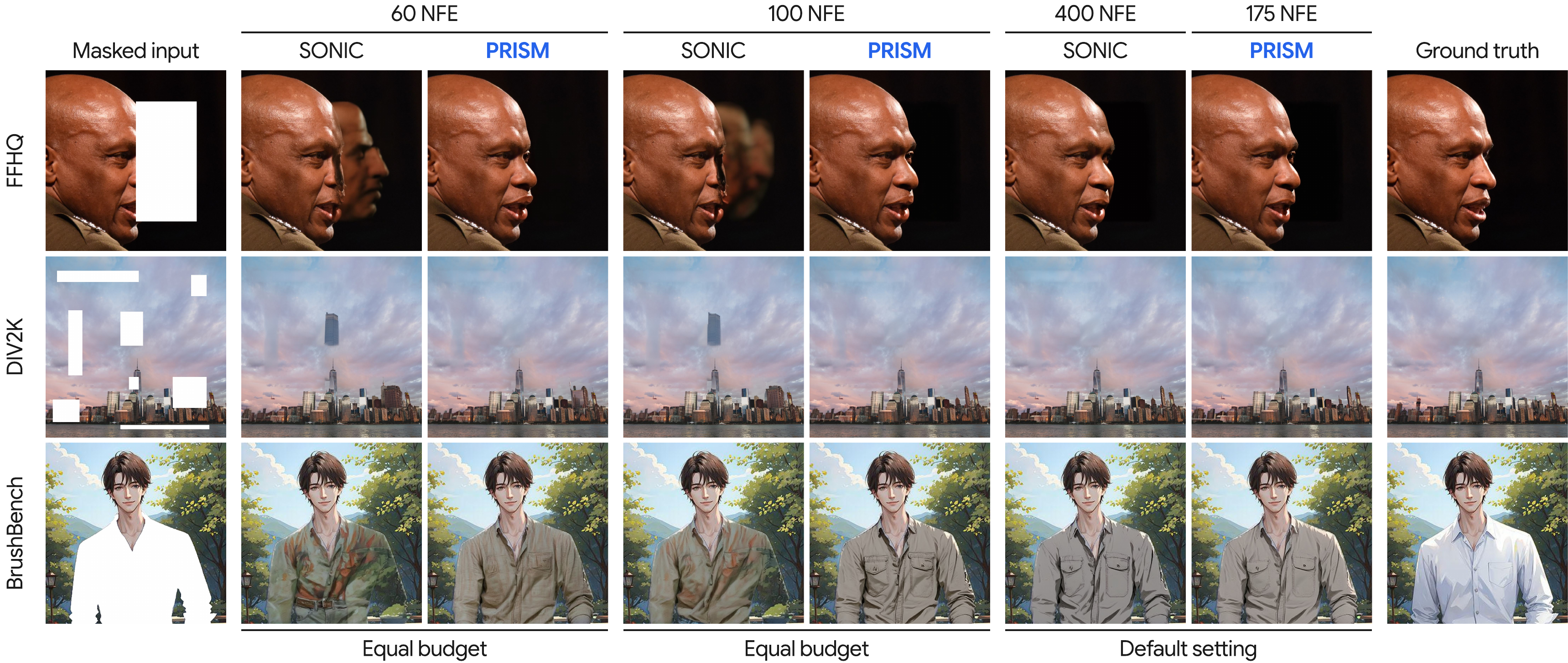}
  \caption{\textbf{Qualitative results.}
  Both methods start from the same masked input, prompt, and initial noise; the NFE above each pair counts noise optimization only, with the schedules of Table~\ref{tab:nfe-sweep}.
  \emph{Equal budget} (60 and 100 NFE): with only 3 and 5 full-depth updates, SONIC leaves content inconsistent with the observed region (a duplicated face, a spurious object on the water, an incoherent shirt texture), while PRISM already produces a coherent fill.
  \emph{Default setting}: PRISM at 175 NFE is on par with SONIC at 400 NFE.}
  \label{fig:qualitative}
\end{figure*}

\subsection{Adam-Metric Constrained Updates}
\label{sec:constrained-updates}

The progressive reconstruction loss determines the update signal, while the feasible noise set controls where that update can move the initial noise. We impose two requirements: keep the noise on unsupervised coordinates fixed, and preserve the initial norm of the supervised component. The spatial restriction confines direct noise modifications to the supervised coordinates \cite{baek2026sonic}. The norm constraint prevents the noise expansion observed during surrogate-based optimization (Fig.~\ref{fig:constraint-power}), mitigating radial drift under a Gaussian prior \cite{shi2026mono}. It also improves the inpainting result, by a margin that grows as the depth decreases: on 100 FFHQ images, the mean relative LPIPS reduction is 4.1\%, 3.0\%, and 0.6\% at fixed depths $K=5$, $10$, and $15$ (Fig.~\ref{fig:constraint-lpips}).

\subsubsection*{Feasible Noise Manifold}

While the loss weights coordinates softly, the feasible set requires a binary partition.
We define the support mask $\mathbf m = \mathbb I[\mathbf w > \mathbf 0] \in \{0, 1\}^d$. Every coordinate that receives a reconstruction signal, including fractional boundary cells, is optimized, and only coordinates with zero weight are frozen.
Let $\mathbf c=(1-\mathbf m)\odot\mathbf x_T^{(0)}$ be the frozen noise on unsupervised coordinates, and let $\mathbf z=\mathbf m\odot\mathbf x_T$ be the component that can change (the supervised component).
The spectral parameterization becomes

\begin{equation}
\mathbf x_T = \mathbf c+\mathbf m\odot\mathcal F^{-1}(\mathbf X_T) = \mathbf c+\mathbf z.
\end{equation}

Setting $r=\|\mathbf m\odot\mathbf x_T^{(0)}\|_2$, the spatial and norm constraints define an affine sphere:

\begin{equation}
\mathcal M = \left\{ \mathbf c+\mathbf z: \mathbf m\odot\mathbf z=\mathbf z,\; \|\mathbf z\|_2=r \right\}.
\end{equation}

Because $\mathbf m$ is binary, $\mathbf c$ and $\mathbf z$ have disjoint support, and every feasible noise also satisfies $\|\mathbf x_T\|_2=\|\mathbf x_T^{(0)}\|_2$.
At $\mathbf x_T^{(i)}=\mathbf c+\mathbf z^{(i)}$, the tangent space is

\begin{equation}
T_{\mathbf x_T^{(i)}}\mathcal M = \left\{ \mathbf h: \mathbf m\odot\mathbf h=\mathbf h,\; \langle\mathbf z^{(i)},\mathbf h\rangle=0 \right\}.
\end{equation}

% ---------------- FFHQ ----------------
\begin{table*}[t]
  \centering
  \caption{\textbf{Quantitative comparison on FFHQ (1,000 images).}
  Rows above the line are reported by SONIC~\cite{baek2026sonic}; SONIC and PRISM are evaluated under the same protocol, with the same backbone (SD3.5-medium, CFG 2.0) and initial noise.
  $K_{\mathrm{low}}{\times}n_{\mathrm{low}}\!\to\!K_{\mathrm{high}}{\times}n_{\mathrm{high}}$: $n_{\mathrm{low}}$ updates at denoising depth $K_{\mathrm{low}}$, then $n_{\mathrm{high}}=N-n_{\mathrm{low}}$ at depth $K_{\mathrm{high}}$.
  Opt.\ NFE excludes the shared 20-step BLD pass.
  \textbf{Bold}: best, \underline{underline}: second best.}
  \label{tab:ffhq}
  \small
  \setlength{\tabcolsep}{3pt}
  \begin{tabular*}{\textwidth}{@{\extracolsep{\fill}}llrrrrrrrrr@{}}
    \toprule
    Method & $K{\times}N$ schedule & Opt.\ NFE$\downarrow$
      & PSNR$\uparrow$ & SSIM$\uparrow$ & LPIPS$\downarrow$ & FID$\downarrow$
      & HPS v2.1$\uparrow$ & CLIP$\uparrow$ & IR$\uparrow$ & AS$\uparrow$ \\
    \midrule
    BLD-SD3.5~\cite{avrahami2023bld}    & -- & -- 
    & 17.592 & 0.824 & 0.180 & 25.84 & 0.213 & 22.456 & 0.038 & 5.136 \\
    FLAIR~\cite{erbach2026flair}      & -- & -- 
    & \textbf{23.100} & 0.823 & 0.266 & 18.98 & 0.240 & 24.122 & 0.220 & 5.735 \\
    FlowChef~\cite{patel2025flowchef}& -- & -- 
    & 19.624 & 0.828 & 0.193 & 20.71 & 0.214 & 22.178 & -0.021 & 5.074 \\
    FlowDPS~\cite{kim2025flowdps}  & -- & -- 
    & 20.215 & 0.760 & 0.374 & 48.33 & 0.234 & \textbf{25.076} & 0.025 & 5.792 \\
    \midrule
    SONIC~\cite{baek2026sonic}      & $20{\times}20$ & 400 
    & \underline{22.775} & \underline{0.850} & \underline{0.118} & \underline{12.49} & \underline{0.245} & 24.084 & \underline{0.303} & \textbf{5.901} \\
    PRISM (Ours) & $5{\times}15\!\to\!20{\times}5$  & \textbf{175} 
    & 22.738 & \textbf{0.854} & \textbf{0.112} & \textbf{11.33} & \textbf{0.247} & \underline{24.305} & \textbf{0.305} & \underline{5.870} \\
    \bottomrule
  \end{tabular*}
\end{table*}

\subsubsection*{Adam-Metric Tangent Projection}

We enforce feasibility on the adaptive step proposed by Adam.
Adam's moments are estimated from the raw spectral reconstruction gradient, and the constraint correction is applied afterward; projecting the gradient before moment estimation would instead accumulate the geometric correction in the moments.
We then choose the feasible tangent step closest to Adam's candidate under the metric induced by Adam's adaptive scales.

Let $\boldsymbol\mu^{(i)}$ be Adam's first moment before bias correction, and let $\mathbf D^{(i)}$ be its positive diagonal scaling matrix, incorporating the learning rate, bias corrections, second-moment normalization, and numerical stabilizer $\delta$. The candidate spectral step is $\Delta\mathbf X_T^{(i)}=-\mathbf D^{(i)}\boldsymbol\mu^{(i)}$. Define the linear map from spectral increments to supervised noise increments by $\mathbf B\Delta\mathbf X=\mathbf m\odot\mathcal F^{-1}(\Delta\mathbf X)$. We then set

\begin{equation}
\mathbf p^{(i)} = \mathbf B\Delta\mathbf X_T^{(i)},
\qquad
\mathbf A^{(i)} = \mathbf B\mathbf D^{(i)}\mathbf B^\top.
\end{equation}

The adjoint $\mathbf B^\top$ applies the spatial mask followed by the adjoint of the inverse real FFT. The candidate $\mathbf p^{(i)}$ already preserves spatial support, but generally has a radial component.

On the supervised subspace $\mathcal S=\{\boldsymbol\xi \in \mathbb R^d:\mathbf m\odot\boldsymbol\xi=\boldsymbol\xi\}$, $\mathbf A^{(i)}$ is positive definite. Its Moore--Penrose pseudoinverse $\mathbf G^{(i)}=(\mathbf A^{(i)})^+$ therefore defines a metric on $\mathcal S$, with $\|\mathbf u\|_{\mathbf G^{(i)}}^2=\mathbf u^\top\mathbf G^{(i)}\mathbf u$. The closest feasible tangent step has the closed form

\begin{align}
\mathbf h^{(i)}
&= \operatorname*{arg\,min}_{\mathbf h\in T_{\mathbf x_T^{(i)}}\mathcal M} \frac12\|\mathbf h-\mathbf p^{(i)}\|_{\mathbf G^{(i)}}^2 \nonumber\\
&= \mathbf p^{(i)} - \mathbf A^{(i)}\mathbf z^{(i)} \frac{\langle\mathbf z^{(i)},\mathbf p^{(i)}\rangle} {\langle\mathbf z^{(i)},\mathbf A^{(i)}\mathbf z^{(i)}\rangle}.
\label{eq:tangent-step}
\end{align}

The correction acts along $\mathbf A^{(i)}\mathbf z^{(i)}$ and enforces tangency while minimizing the change from $\mathbf p^{(i)}$ in the Adam-induced metric.
Computing it requires only applications of $\mathbf B$, $\mathbf B^\top$, and the diagonal matrix $\mathbf D^{(i)}$; neither a dense matrix nor a pseudoinverse is formed.

\subsubsection*{Constraint-Preserving Update}

We apply the tangent step using the exponential map of the standard Euclidean sphere as a retraction. With the rotation angle $\phi^{(i)}=\|\mathbf h^{(i)}\|_2/r$,

\begin{equation}
\mathbf z^{(i+1)} = \mathbf z^{(i)}\cos\phi^{(i)} + r\frac{\mathbf h^{(i)}}{\|\mathbf h^{(i)}\|_2}\sin\phi^{(i)}.
\end{equation}

The learning rate is already included in $\mathbf D^{(i)}$, so no additional step size is applied. We then set $\mathbf x_T^{(i+1)}=\mathbf c+\mathbf z^{(i+1)}$ and synchronize the spectral parameters, $\mathbf X_T^{(i+1)}=\mathcal F(\mathbf x_T^{(i+1)})$.
Adam's moments are retained across these assignments. Each update thus preserves the frozen noise outside the supervised support and the initial norm within it.

\section{Experiments}

\subsection{Experimental Setup}
\label{sec:experimental-setup}

\noindent \textbf{Frequency-domain diagnostics.}
All latent-space frequency analyses use the radial bands
low ($f\le0.125$, including DC), mid ($0.125<f\le0.25$), and high ($f>0.25$),
where $f$ is the radial spatial frequency in cycles per latent cell.
The bandwise relative error of a prediction $\hat{\mathbf x}$ against a reference $\mathbf x^{\mathrm{ref}}$ is $e_b=\|P_b(\hat{\mathbf x}-\mathbf x^{\mathrm{ref}})\|_2/\|P_b\mathbf x^{\mathrm{ref}}\|_2$, where $P_b$ retains the frequencies in band $b$; the reference is the target latent $\bar{\mathbf x}_0$ in Figs.~\ref{fig:low-frequency-at-recon} and \ref{fig:fixed-k-reconstruction}.
We normalize per image before averaging.

\noindent \textbf{Datasets and masks.} We follow the evaluation protocol of SONIC \cite{baek2026sonic} exactly. On FFHQ \cite{karras2019ffhq}, we use the first 1,000 images with a fixed rectangular mask that covers roughly half of the face. On DIV2K \cite{agustsson2017div2k}, we center-crop the 800 training images and apply the same six-rectangle mask to all of them, at the locations used by FLAIR \cite{erbach2026flair}. On BrushBench \cite{ju2024brushnet}, we use all 600 images with their segmentation-based masks. For FFHQ and DIV2K, we use the VLM-generated prompts released with SONIC; for BrushBench, we use the dataset prompts. Every method receives the same prompt for a given image.

\noindent \textbf{Baselines.} We compare against the training-free methods evaluated by SONIC, all built on the same Stable Diffusion 3.5 (medium) \cite{esser2024sd3} backbone with CFG scale 2.0: BLD-SD3.5 \cite{avrahami2023bld}, FLAIR \cite{erbach2026flair}, FlowChef \cite{patel2025flowchef}, and FlowDPS \cite{kim2025flowdps}, each at its default NFE.

\begin{table}[t]
  \centering
  \caption{\textbf{Quality versus optimization budget on FFHQ.}
  Schedule notation as in Table~\ref{tab:ffhq}. NFE counts noise optimization only; Time is the total per image, including the final 20-step BLD pass, on a single RTX 5090.}
  \label{tab:nfe-sweep}
  \small
  \setlength{\tabcolsep}{3pt}
  \begin{tabular*}{\columnwidth}{@{\extracolsep{\fill}}llrrrr@{}}
    \toprule
    Method & $K{\times}N$ schedule & NFE & Time\ (s) & LPIPS$\downarrow$ & FID$\downarrow$ \\
    \midrule
    SONIC & $20{\times}3$ & 60 & 13.2 & 0.147 & 14.75 \\
    & $20{\times}5$ & 100 & 20.5 & 0.138 & 13.46 \\
    & $20{\times}10$ & 200 & 35.9 & 0.124 & 12.35 \\
    & $20{\times}20$ & 400 & 68.6 & 0.118 & 12.49 \\
    \midrule
    PRISM & $5{\times}4 \!\to\! 20{\times}2$ & 60 & 13.5 & 0.125 & 12.41 \\
    & $5{\times}8 \!\to\! 20{\times}3$ & 100 & 19.5 & 0.116 & 11.44 \\
    & $5{\times}15 \!\to\! 20{\times}5$ & 175 & 31.4 & \textbf{0.112} & \textbf{11.33} \\
    \cmidrule{2-6}
    & $10{\times}20$ {\scriptsize (w/o prog.\ sched.)} & 200 & 36.3 & 0.118 & 13.35 \\
    \bottomrule
  \end{tabular*}
\end{table}

\begin{table*}[t]
  \centering
  \caption{\textbf{Quantitative comparison on DIV2K (800 images) and BrushBench (600 images).}
  Same protocol, schedules, and notation as Table~\ref{tab:ffhq}. Preference metrics are reported in Tables~\ref{tab:div2k-full} and~\ref{tab:brushbench-full}.}
  \label{tab:div2k-brushbench}
  \small
  \setlength{\tabcolsep}{3pt}
  \begin{tabular*}{\textwidth}{@{\extracolsep{\fill}}lrrrrrrrrr@{}}
    \toprule
    & & \multicolumn{4}{c}{DIV2K} & \multicolumn{4}{c}{BrushBench} \\
    \cmidrule{3-6} \cmidrule{7-10}
    Method & Opt.\ NFE$\downarrow$
      & PSNR$\uparrow$ & SSIM$\uparrow$ & LPIPS$\downarrow$ & FID$\downarrow$
      & PSNR$\uparrow$ & SSIM$\uparrow$ & LPIPS$\downarrow$ & FID$\downarrow$ \\
    \midrule
    BLD-SD3.5~\cite{avrahami2023bld} & --
      & 19.768 & 0.789 & 0.144 & 25.33
      & 18.234 & 0.854 & 0.169 & 51.66 \\
    FLAIR~\cite{erbach2026flair} & --
      & \textbf{23.128} & 0.760 & 0.298 & 22.42
      & \textbf{19.986} & 0.855 & 0.201 & 51.64 \\
    FlowChef~\cite{patel2025flowchef} & --
      & 20.067 & 0.748 & 0.237 & 30.48
      & 18.711 & 0.856 & 0.161 & 53.57 \\
    FlowDPS~\cite{kim2025flowdps} & --
      & 20.596 & 0.628 & 0.424 & 46.61
      & 18.269 & 0.775 & 0.360 & 67.73 \\
    \midrule
    SONIC~\cite{baek2026sonic} & 400
      & 21.284 & \underline{0.803} & \underline{0.115} & \underline{17.70}
      & 19.014 & \underline{0.861} & \underline{0.153} & \underline{48.07} \\
    PRISM (Ours) & \textbf{175}
      & \underline{21.329} & \textbf{0.806} & \textbf{0.105} & \textbf{15.64}
      & \underline{19.418} & \textbf{0.864} & \textbf{0.148} & \textbf{45.50} \\
    \bottomrule
  \end{tabular*}
\end{table*}

\noindent \textbf{Implementation details.} All optimization-based variants share the setup of SONIC: SD3.5-medium, CFG scale 2.0, a $T{=}20$ step Euler sampler, 20 noise updates with Adam in the spectral domain (learning rate 3.0, $\delta{=}10^{-8}$), nearest-pixel infill of the missing region before VAE encoding, and a latent L2 loss on the observed region. The initial noise is drawn once with a fixed seed and shared across all methods. After optimization, the last iterate initializes a 20-step BLD pass at $1024\times1024$. Our method changes only how each update evaluates the loss (the depth-$K$ Tweedie estimate $\hat{\mathbf x}_{0|T-K+1}$ on the same $T{=}20$ grid) and how it applies the step (Sec.~\ref{sec:constrained-updates}). In the notation of Table~\ref{tab:ffhq}, PRISM uses a two-stage schedule on all datasets, $5{\times}15\to20{\times}5$ (175 NFE). Table~\ref{tab:nfe-sweep} additionally varies the number of updates for both methods.

\noindent \textbf{NFE accounting.} We count one NFE per denoiser call, treating the conditional and unconditional CFG branches as a single evaluation. ``Opt.\ NFE'' counts only the noise optimization; the final 20-step BLD pass is shared by all optimization-based methods.

\noindent \textbf{Metrics.} We report the metrics of SONIC: PSNR, SSIM \cite{wang2004ssim}, LPIPS \cite{zhang2018lpips}, FID \cite{heusel2017fid}, HPS v2.1 \cite{wu2023hpsv2}, CLIP score \cite{radford2021clip}, ImageReward (IR) \cite{xu2023imagereward}, and Aesthetic Score (AS) \cite{schuhmann2022laionaesthetic}. All are computed on $1024\times1024$ outputs. Per-image PSNRs are averaged arithmetically. As noted by SONIC and FLAIR, PSNR rewards blurry fills in inpainting, so we read it together with LPIPS and FID.

\subsection{Main Results}

Tables~\ref{tab:ffhq} and~\ref{tab:div2k-brushbench} compare all methods on the three benchmarks. The key comparison is SONIC vs.\ PRISM, since both rows share the same backbone, initial noise, number of updates, and evaluation protocol. With 175 optimization NFE, 44\% of SONIC's 400, PRISM improves LPIPS and FID over SONIC on every dataset.

\noindent \textbf{FFHQ.} PRISM lowers LPIPS from 0.118 to 0.112 and FID from 12.49 to 11.33, and raises SSIM from 0.850 to 0.854. PSNR stays within 0.04\,dB of SONIC, and HPS v2.1, CLIP, and IR are on par or slightly higher; SONIC retains the higher AS (5.901 vs.\ 5.870). FLAIR attains the highest PSNR but has more than twice the LPIPS of the noise-optimization methods, consistent with the blurry fills reported by SONIC.

\noindent \textbf{DIV2K.} The trend repeats with multiple scattered rectangular masks. PRISM improves LPIPS (0.105 vs.\ 0.115), FID (15.64 vs.\ 17.70), SSIM (0.806 vs.\ 0.803), and PSNR (21.33 vs.\ 21.28\,dB) over SONIC, and matches or exceeds it on all four preference metrics.

\noindent \textbf{BrushBench.} The improvements carry over to free-form segmentation masks, which often cover entire objects. PSNR improves by 0.40\,dB, LPIPS drops from 0.153 to 0.148, and FID from 48.07 to 45.50, while HPS v2.1 and IR are on par with SONIC. BLD-SD3.5 remains strongest on the preference metrics (HPS, CLIP, IR, AS), which score image quality and prompt alignment rather than consistency with the observation.

\noindent \textbf{Quality under a reduced budget.} Table~\ref{tab:nfe-sweep} varies the optimization budget on FFHQ. 
SONIC can lower its cost by taking fewer updates: its LPIPS degrades from 0.118 at 400 NFE to 0.124, 0.138, and 0.147 at 200, 100, and 60 NFE, and its FID, flat down to 200 NFE (12.49 and 12.35), rises to 13.46 and 14.75.
PRISM spends most of its updates at depth 5, so the same budget buys more of them: at 100 NFE it takes 11 updates where SONIC takes 5, and reaches LPIPS 0.116 and FID 11.44 against 0.138 and 13.46. 
Both are already better than SONIC at any budget, in 19.5\,s instead of 68.6\,s per image. 
Even at 60 NFE, PRISM matches the FID of SONIC at 400 NFE (12.41 vs.\ 12.49). 
At 175 NFE, it reaches 0.112 and 11.33 in 31.4\,s. 
A fixed depth of $K{=}10$ matches SONIC's LPIPS at half the cost (0.118) but not its FID (13.35), which the two-stage schedule improves on with 60 NFE.
Fig.~\ref{fig:qualitative} compares the two methods visually at these budgets.

\noindent \textbf{Efficiency.} Optimization dominates the cost of SONIC: 400 of its 420 NFE are spent before inpainting begins. Including the final pass, PRISM cuts the total from 420 to 195 NFE ($-$54\%). Because neither method back-propagates through the denoiser, wall-clock time follows NFE closely: the measured time per image falls from 68.6\,s to 31.4\,s ($-$54\%, Table~\ref{tab:nfe-sweep}).

\section{Conclusion}
\label{sec:conclusion}

We presented PRISM, a training-free method that reduces the cost of initial noise optimization for inpainting by evaluating each update on a partial-denoising clean estimate. Jacobian-free noise updates mainly correct low-frequency structure, which a few denoising steps already recover, so PRISM optimizes at a shallow depth first and reserves full denoising for the late updates that refine details. A fixed-norm constraint, enforced by projecting each Adam step in its own adaptive metric, suppresses the noise inflation that shallow estimates cause. On FFHQ, DIV2K, and BrushBench, PRISM improves LPIPS and FID over SONIC~\cite{baek2026sonic} with 175 instead of 400 optimization NFE, reducing the time per image from 68.6\,s to 31.4\,s.

\noindent \textbf{Limitations and future work.} The depth schedule is set by hand and limited to two stages; choosing the depth adaptively is left for future work. Quality can also degrade beyond a certain number of updates, and we leave a stopping criterion to future work as well. We study inpainting only, but our observations concern the noise optimization and not the mask, so other inverse problems and image editing are natural next steps.

\section*{LLM Usage Statement}
We used generative AI tools, including Claude Code (Anthropic) and Codex (OpenAI), to assist with experimental code implementation and linguistic polishing of the manuscript.
All research ideas, methodological developments, experimental designs, manuscript organization, and figure and table designs were independently conceived and developed by the authors. 
All AI-assisted outputs were reviewed and verified by the authors, who take full responsibility for the scientific claims, experimental results, and final content of this work.

{
    \small
    \bibliographystyle{ieeenat_fullname}
    \bibliography{main}
}

\clearpage

\maketitlesupplementary
\appendix

% Number supplementary figures and tables as S1, S2, ...
\setcounter{figure}{0}
\setcounter{table}{0}
\renewcommand{\thefigure}{S\arabic{figure}}
\renewcommand{\thetable}{S\arabic{table}}
\renewcommand{\theHfigure}{S\arabic{figure}}
\renewcommand{\theHtable}{S\arabic{table}}

% ---------------- DIV2K ----------------
\begin{table}[b]
  \centering
  \caption{\textbf{Quantitative comparison on DIV2K (800 images).} Same protocol, schedules, and notation as Table~\ref{tab:ffhq}.}
  \label{tab:div2k-full}
  \small
  \setlength{\tabcolsep}{3pt}
  \begin{tabular*}{\columnwidth}{@{\extracolsep{\fill}}lrrrrr@{}}
    \toprule
    Method & Opt.\ NFE$\downarrow$
      & HPS v2.1$\uparrow$ & CLIP$\uparrow$ & IR$\uparrow$ & AS$\uparrow$ \\
    \midrule
    BLD-SD3.5~\cite{avrahami2023bld}    & -- 
    & \textbf{0.255} & \textbf{27.752} & \textbf{0.389} & 5.883 \\
    FLAIR~\cite{erbach2026flair}      & -- 
    & 0.248 & 27.586 & 0.290 & 5.909 \\
    FlowChef~\cite{patel2025flowchef}& -- 
    & 0.251 & 27.277 & 0.169 & 5.062 \\
    FlowDPS~\cite{kim2025flowdps}  & -- 
    & 0.237 & 27.583 & 0.179 & 5.802 \\
    \midrule
    SONIC~\cite{baek2026sonic}      & 400 
    & \underline{0.253} & 27.613 & 0.309 & \underline{5.927} \\
    PRISM (Ours) & \textbf{175} 
    & \textbf{0.255} & \underline{27.743} & \underline{0.320} & \textbf{5.960} \\
    \bottomrule
  \end{tabular*}
\end{table}

% ---------------- BrushBench ----------------
\begin{table}[b]
  \centering
  \caption{\textbf{Quantitative comparison on BrushBench (600 images).} Same protocol, schedules, and notation as Table~\ref{tab:ffhq}.}
  \label{tab:brushbench-full}
  \small
  \setlength{\tabcolsep}{3pt}
  \begin{tabular*}{\columnwidth}{@{\extracolsep{\fill}}lrrrrr@{}}
    \toprule
    Method & Opt.\ NFE$\downarrow$
      & HPS v2.1$\uparrow$ & CLIP$\uparrow$ & IR$\uparrow$ & AS$\uparrow$ \\
    \midrule
    BLD-SD3.5~\cite{avrahami2023bld}    & -- 
    & \textbf{0.267} & \textbf{27.262} & \textbf{1.211} & \textbf{6.072} \\
    FLAIR~\cite{erbach2026flair}      & -- 
    & 0.255 & 26.655 & 1.007 & 5.978 \\
    FlowChef~\cite{patel2025flowchef}& -- 
    & 0.253 & 26.680 & 0.975 & 5.826 \\
    FlowDPS~\cite{kim2025flowdps}  & -- 
    & 0.248 & \underline{27.045} & 0.895 & 5.909 \\
    \midrule
    SONIC~\cite{baek2026sonic}      & 400 
    & 0.263 & 26.890 & \underline{1.188} & 6.061 \\
    PRISM (Ours) & \textbf{175} 
    & \underline{0.265} & 26.921 & \underline{1.188} & \underline{6.071} \\
    \bottomrule
  \end{tabular*}
\end{table}

\section{Additional Quantitative Results}

Table~\ref{tab:div2k-brushbench} in the main paper reports only the reconstruction and distribution metrics on DIV2K and BrushBench due to space limits. Tables~\ref{tab:div2k-full} and~\ref{tab:brushbench-full} provide the remaining preference metrics (HPS v2.1, CLIP, IR, AS) for the same runs.

With 44\% of SONIC's optimization NFE, PRISM matches or exceeds SONIC on all four preference metrics on both datasets. On DIV2K, it ties BLD-SD3.5 for the best HPS v2.1, attains the best AS, and ranks second on CLIP and IR. On BrushBench, BLD-SD3.5 is strongest on all four metrics, with PRISM second on HPS v2.1, IR, and AS.
These metrics assess prompt alignment, learned preference, and aesthetics without directly measuring consistency with the observation, and favor BLD-SD3.5, which samples without optimizing the noise toward the observation.
This comes at the cost of fidelity: BLD-SD3.5 has worse LPIPS and FID than PRISM on both datasets (Table~\ref{tab:div2k-brushbench}), while its margin over PRISM on the preference metrics is mostly small.

\begin{figure}[b]
  \centering
  \includegraphics[width=\columnwidth]{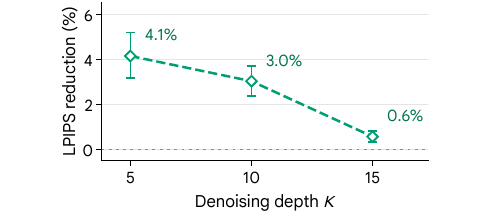}
  \caption{\textbf{The norm constraint improves inpainting more at shallower depths.}
  Inpainting on 100 FFHQ images after 20 noise updates at fixed denoising depth $K\in\{5,10,15\}$, followed by a 20-step BLD pass (same runs as Fig.~\ref{fig:constraint-power}).
  Labels show the mean of per-image relative LPIPS reductions;
  error bars are 95\% image-bootstrap confidence intervals of that mean.}
  \label{fig:constraint-lpips}
\end{figure}

\begin{figure*}[t]
  \centering
  \includegraphics[width=\linewidth]{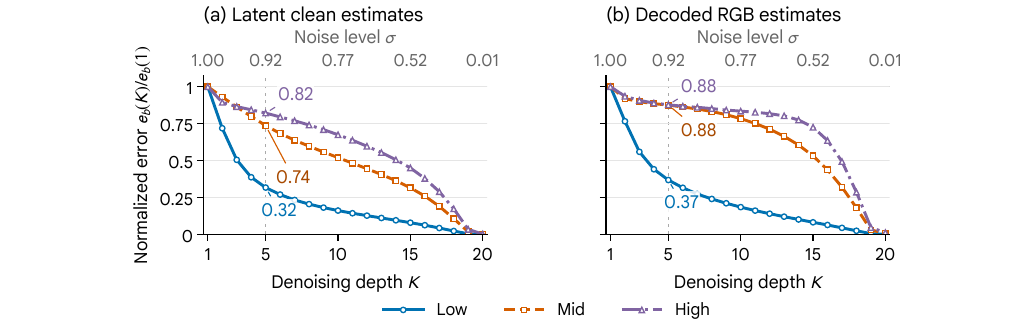}
  \caption{\textbf{Low frequencies approach the final output earlier.}
  Bandwise relative error $e_b$ of clean estimates at denoising depth $K$ against the final 20-step sample of the same trajectory, normalized per prompt by its value at $K=1$ (SD3.5-medium, 100 FFHQ prompts).
  Curves show means; labels give values at $K=5$ ($\sigma\approx0.92$).}
  \label{fig:partial-denoising-frequency}
\end{figure*}

\section{Frequency Analysis of Partial Denoising}

Fig.~\ref{fig:partial-denoising-frequency} directly measures
how rapidly partial-denoising clean estimates approach the final sample in each frequency band.
For each of 100 FFHQ prompts, we run the 20-step sampler of SD3.5-medium without any noise optimization and compare the depth-$K$ clean estimate $\hat{\mathbf x}_{0|T-K+1}$ (Sec.~\ref{sec:clean-estimate}) with the final sample of the same trajectory, using the bandwise relative error $e_b$ of Sec.~\ref{sec:experimental-setup} normalized by its value at $K=1$.

The normalized error decreases most rapidly in the low-frequency band. In latent space (Fig.~\ref{fig:partial-denoising-frequency}a), 5 of 20 velocity evaluations reduce the low-band error to 0.32 of its one-step value, while the mid and high bands remain at 0.74 and 0.82. Fig.~\ref{fig:partial-denoising-frequency}b repeats the measurement after decoding the latent estimates to $1024\times1024$ RGB images, applying the same cutoffs in cycles per pixel. Because the VAE downsamples by a factor of 8, these bands are not matched to the latent bands in physical frequency, and the panel serves as a complementary check. At $K=5$, the normalized errors are 0.37 for the low band and 0.88 for both the mid and high bands. As in latent space, the low band approaches the final output earliest.

Together with the fixed-depth optimization results in Fig.~\ref{fig:fixed-k-reconstruction}, this earlier reduction in low-frequency error supports using shallow estimates for the initial structure updates and deeper estimates for subsequent refinement.

\section{Ablation Study}

\textbf{Norm constraint.} Fig.~\ref{fig:constraint-lpips} compares inpainting with and without the norm constraint on 100 FFHQ images, using the runs of Fig.~\ref{fig:constraint-power}: 20 noise updates at a fixed denoising depth $K$, followed by the 20-step BLD pass.
The unconstrained variant applies the spectral Adam candidate step directly on the same supervised support, without tangent projection or retraction; all other settings are unchanged.
The constraint lowers LPIPS at all evaluated depths, and the gain grows as the surrogate becomes shallower: the mean relative reduction is 0.6\%, 3.0\%, and 4.1\% at $K=15$, $10$, and $5$. 
This ordering mirrors the noise expansion in Fig.~\ref{fig:constraint-power}, where the unconstrained noise power increases more at shallower depths, suggesting that this expansion contributes to the degradation of the final sample.
These results support norm control during noise optimization, particularly with shallow surrogates.

\noindent \textbf{Resetting Adam's state.} At the stage transition, PRISM keeps the current noise but resets Adam's first moment, second moment, and step counter (Sec.~\ref{sec:progressive-depth}). 
The moments accumulated during the shallow stage are estimated from the depth-$K_{\mathrm{low}}$ surrogate, whose updates are concentrated in the low band. 
Carrying them over would keep steering and scaling the full-depth updates with these low-frequency statistics, although the deeper stage is meant to correct the details that the shallow surrogate does not resolve.

\begin{figure}[b]
  \centering
  \includegraphics[width=\columnwidth]{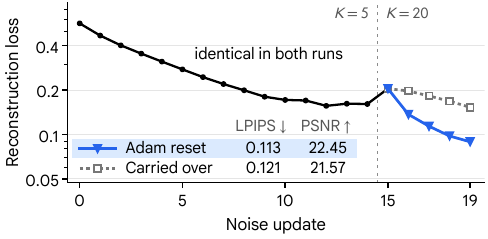}
  \caption{\textbf{Carrying Adam's state across the stage transition slows loss reduction in the full-depth stage.}
  Mean reconstruction loss at each noise update for the $5{\times}15 \!\to\! 20{\times}5$ schedule on 100 FFHQ images,
  with Adam's moments and step counter reset at the transition or carried over.
  The runs coincide through update 15, the first evaluated at $K=20$, where the loss rises because the reconstruction surrogate changes.
  The legend lists LPIPS and PSNR of the final inpainting results.}
  \label{fig:adam-reset-loss}
\end{figure}

Fig.~\ref{fig:adam-reset-loss} compares the two choices for the $5{\times}15\!\to\!20{\times}5$ schedule on 100 FFHQ images. The runs are identical up to the transition, where the loss rises because the surrogate changes. Afterwards, the reset run decreases the full-depth loss much faster: during the full-depth stage it falls from about 0.20 to about 0.09, whereas the carried-over run only reaches about 0.15. The final inpainting results improve accordingly, from 0.121 to 0.113 in LPIPS and from 21.57 to 22.45\,dB in PSNR.

The reset has one side effect. For each real spectral coordinate with gradient $g$, the first Adam candidate after a reset is $-\eta g/(|g|+\delta)$, where $\eta$ is the learning rate and $\delta$ is Adam's numerical stabilizer. This approaches a sign step when $|g|\gg\delta$ and can change the update magnitude abruptly.
For SD3.5-medium, we use a two-stage schedule with a single reset to limit changes in the candidate step scaling.

\section{Compatibility with Other Samplers}

\begin{table}[t]
  \centering
  \caption{\textbf{PRISM with other inpainting samplers} on the first 100 FFHQ images.
  ``Random'' starts the sampler from the unoptimized initial noise.
  Opt.\ NFE counts noise optimization only, and PRISM uses the schedules of Table~\ref{tab:nfe-sweep}.
  Bold marks the best result for each sampler.}
  \label{tab:samplers}
  \small
  \setlength{\tabcolsep}{2pt}
  \begin{tabular*}{\columnwidth}{@{\extracolsep{\fill}}llrrrr@{}}
    \toprule
    Sampler & Initial noise & Opt.\ NFE
      & PSNR$\uparrow$ & SSIM$\uparrow$ & LPIPS$\downarrow$ \\
    \midrule
    FlowChef~\cite{patel2025flowchef}
      & Random & --  & 19.78 & 0.7442 & 0.2710 \\
    & SONIC   & 400 & 20.60 & 0.7672 & 0.2467 \\
    & PRISM   & 100 & \textbf{20.76} & 0.7665 & \textbf{0.2228} \\
    & PRISM   & 175 & 20.58 & \textbf{0.7703} & 0.2383 \\
    \midrule
    RePaint~\cite{lugmayr2022repaint}
      & Random & --  & 21.83 & 0.8562 & 0.1398 \\
    & SONIC   & 400 & 22.45 & 0.8564 & 0.1287 \\
    & PRISM   & 100 & 22.50 & 0.8607 & 0.1223 \\
    & PRISM   & 175 & \textbf{22.59} & \textbf{0.8613} & \textbf{0.1190} \\
    \midrule
    LanPaint~\cite{zheng2025lanpaint}
      & Random & --  & 22.01 & 0.8523 & 0.1145 \\
    & SONIC   & 400 & 22.72 & 0.8511 & 0.1114 \\
    & PRISM   & 100 & \textbf{22.80} & 0.8566 & 0.1049 \\
    & PRISM   & 175 & 22.79 & \textbf{0.8567} & \textbf{0.1045} \\
    \bottomrule
  \end{tabular*}
\end{table}

PRISM optimizes the initial noise independently of the subsequent inpainting sampler. The preceding experiments use BLD for the final inpainting pass.
Here we pair the optimized noise with three other training-free samplers, FlowChef \cite{patel2025flowchef}, RePaint \cite{lugmayr2022repaint}, and LanPaint \cite{zheng2025lanpaint}, and compare it with the unoptimized noise and with the noise optimized by SONIC.

\noindent \textbf{Samplers.} All three run on SD3.5-medium with 20 steps and CFG scale 2.0, as in the main experiments.
\emph{FlowChef}: we port the official FLUX latent-space inpainting code to SD3.5 with CFG and run it directly at $1024\times1024$, the resolution at which the noise is optimized, keeping the settings of the official demo (step size 1.0, five optimization steps, steering at every denoising step). 
These numbers are therefore not directly comparable to the FlowChef baseline in Table~\ref{tab:ffhq}, which was run at the resolution of the original FlowChef paper and resized to $1024\times1024$.
\emph{RePaint}: we implement the Euler-ODE variant used as a baseline in LanPaint~\cite{zheng2025lanpaint}, which replaces the reverse step of RePaint with an Euler step and uses a jump length of 1.
We perform five velocity evaluations per denoising step, except for a single evaluation at the final step, yielding 96 NFE per inpainting pass. With one evaluation per step, the sampler reduces to BLD.
\emph{LanPaint}: we use the official Diffusers implementation with its default hyperparameters and two Langevin iterations per denoising step.

The noise is optimized exactly as in the main experiments, independently of the sampler. Only the final inpainting pass changes: each sampler replaces BLD and starts from the optimized noise instead of a random one.

\noindent \textbf{Results.} Table~\ref{tab:samplers} shows that the optimized noise improves all three samplers. With 100 optimization NFE, PRISM lowers LPIPS from 0.271 to 0.223 with FlowChef, from 0.140 to 0.122 with RePaint, and from 0.115 to 0.105 with LanPaint, and raises PSNR by 0.7 to 1.0\,dB. The comparison with SONIC also carries over from BLD: at a quarter of the optimization cost, PRISM attains lower LPIPS than SONIC at 400 NFE with every sampler, with PSNR on par or higher. The additional budget from 100 to 175 NFE helps RePaint and leaves LanPaint nearly unchanged, but does not help FlowChef, whose LPIPS and PSNR are best at 100 NFE.

\section{Evaluation on FLUX}
\label{sec:flux}

\begin{table}[t]
  \centering
  \caption{\textbf{PRISM with FLUX.1-dev} on the first 100 FFHQ images.
  ``Random'' runs the 20-step BLD pass from the unoptimized initial noise; PRISM optimizes the same noise with the $5{\times}10\to10{\times}10\to20{\times}10$ schedule before the same pass.
  Opt.\ NFE counts noise optimization only.}
  \label{tab:flux}
  \small
  \setlength{\tabcolsep}{3pt}
  \begin{tabular*}{\columnwidth}{@{\extracolsep{\fill}}lrrrr@{}}
    \toprule
    Initial noise & Opt.\ NFE
      & PSNR$\uparrow$ & SSIM$\uparrow$ & LPIPS$\downarrow$ \\
    \midrule
    Random & --
    & 18.248 & 0.849 & 0.162 \\
    PRISM (Ours) & 350
    & \textbf{18.795} & \textbf{0.859} & \textbf{0.146} \\
    \bottomrule
    \addlinespace[10pt]
    \toprule
    Initial noise & HPS v2.1$\uparrow$
      & CLIP$\uparrow$ & IR$\uparrow$ & AS$\uparrow$ \\
    \midrule
    Random
    & 0.222 & 22.02 & $-$0.131 & 5.281 \\
    PRISM (Ours)
    & \textbf{0.234} & \textbf{22.99} & \textbf{0.073} & \textbf{5.750} \\
    \bottomrule
  \end{tabular*}
\end{table}

We additionally evaluate PRISM with FLUX.1-dev\footnote{\url{https://github.com/black-forest-labs/flux}}, a flow-matching model that differs from SD3.5-medium in architecture and training procedure.

\noindent \textbf{Setup.}
FLUX.1-dev is guidance-distilled and takes the guidance scale as a network input, rather than combining conditional and unconditional predictions.
We use a guidance scale of 2.0 and count each velocity evaluation as one NFE.
We retain the clean estimate, spectral parameterization, norm-constrained update, and final 20-step BLD pass used in the main experiments.
We reduce the learning rate from 3.0 to 1.0 for stable optimization on FLUX and perform more updates ($N=30$) to compensate for the smaller steps.
We use a three-stage schedule, $5{\times}10\to10{\times}10\to20{\times}10$, yielding 350 optimization NFE.
We reset Adam's state at both stage transitions. The lower learning rate limits the size of the first Adam step after each reset, and ten updates at each new depth allow the moments to be re-estimated.

\noindent \textbf{Results.} Table~\ref{tab:flux} compares the BLD pass started from random noise with the same pass started from noise optimized by PRISM.
PRISM improves all reported metrics: PSNR increases from 18.25 to 18.80\,dB, SSIM from 0.849 to 0.859, and LPIPS decreases from 0.162 to 0.146.
These results demonstrate that PRISM remains effective on an additional backbone with an adapted learning rate and schedule.

\section{Additional Implementation Details}

\noindent\textbf{Clean estimate.}
When classifier-free guidance is enabled, $\mathbf v_t$ denotes the guided velocity, and the conditional and unconditional predictions evaluated together in a single batch count as one NFE. For a shifted or nonuniform schedule, the estimator uses the actual noise level $\sigma_{T-K+1}$.

\noindent\textbf{Constrained update.}
All spectral operators are interpreted in real coordinates: Adam treats the real and imaginary parts of the stored half spectrum $\mathbf X_T$ as separate real parameters, and inner products and adjoints are taken in these coordinates.
The adjoint $\mathbf B^\top$ accordingly includes the normalization and half-spectrum weights of the inverse real FFT.

\emph{Projection.}
Eq.~\eqref{eq:tangent-step} selects the feasible tangent step closest to Adam's candidate in the metric induced by its adaptive scaling. The metric determines the tangent correction, and the subsequent retraction preserves the initial norm of the supervised noise component. Adam's moments are estimated from the unprojected spectral gradient, and only the candidate step is corrected. Fig.~\ref{fig:constraint-lpips} evaluates the resulting norm-preserving update against unconstrained spectral Adam.

\emph{Retraction.}
For a zero tangent step, the retraction is defined by continuity as $\mathbf z^{(i+1)}=\mathbf z^{(i)}$.
After the retraction, the spectral parameters are overwritten by $\mathcal F(\mathbf c+\mathbf z^{(i+1)})$, which discards the unconstrained Adam step, while Adam's moments and step counter are left untouched.

\noindent\textbf{Hyperparameters.}
For completeness, we list all settings of PRISM on SD3.5-medium, including those stated in Sec.~\ref{sec:experimental-setup}; the settings that differ for FLUX.1-dev are given in Sec.~\ref{sec:flux}.
We use Adam with a constant learning rate $\eta=3.0$, $(\beta_1,\beta_2)=(0.9,0.999)$, and numerical stabilizer $\delta=10^{-8}$, without weight decay, AMSGrad, or a learning-rate schedule; SONIC uses the same values.
The noise is updated $N=20$ times with the $5{\times}15\to20{\times}5$ schedule on the $T=20$ grid, and the last optimized noise is passed to the final sampler.
The FFT uses the backward normalization, in which $\mathcal F$ is unnormalized and $\mathcal F^{-1}$ is scaled by $1/(HW)$; $\eta$ is expressed in these coordinates.
The sampler is the flow-matching Euler scheduler of SD3.5-medium with its default timestep shift of 3, and CFG scale 2.0 is used for both the optimization and the final pass.

\noindent\textbf{Analysis subset.}
The frequency analyses, ablations, sampler comparison, and FLUX experiment reported on 100 FFHQ images, in the main paper and in this supplement, use the first 100 images of the 1,000-image FFHQ evaluation set and their prompts.

\section{Additional Qualitative Results}

\label{sec:additional-qualitative}

\begin{figure*}[p]
  \centering
  \includegraphics[width=0.99\linewidth]{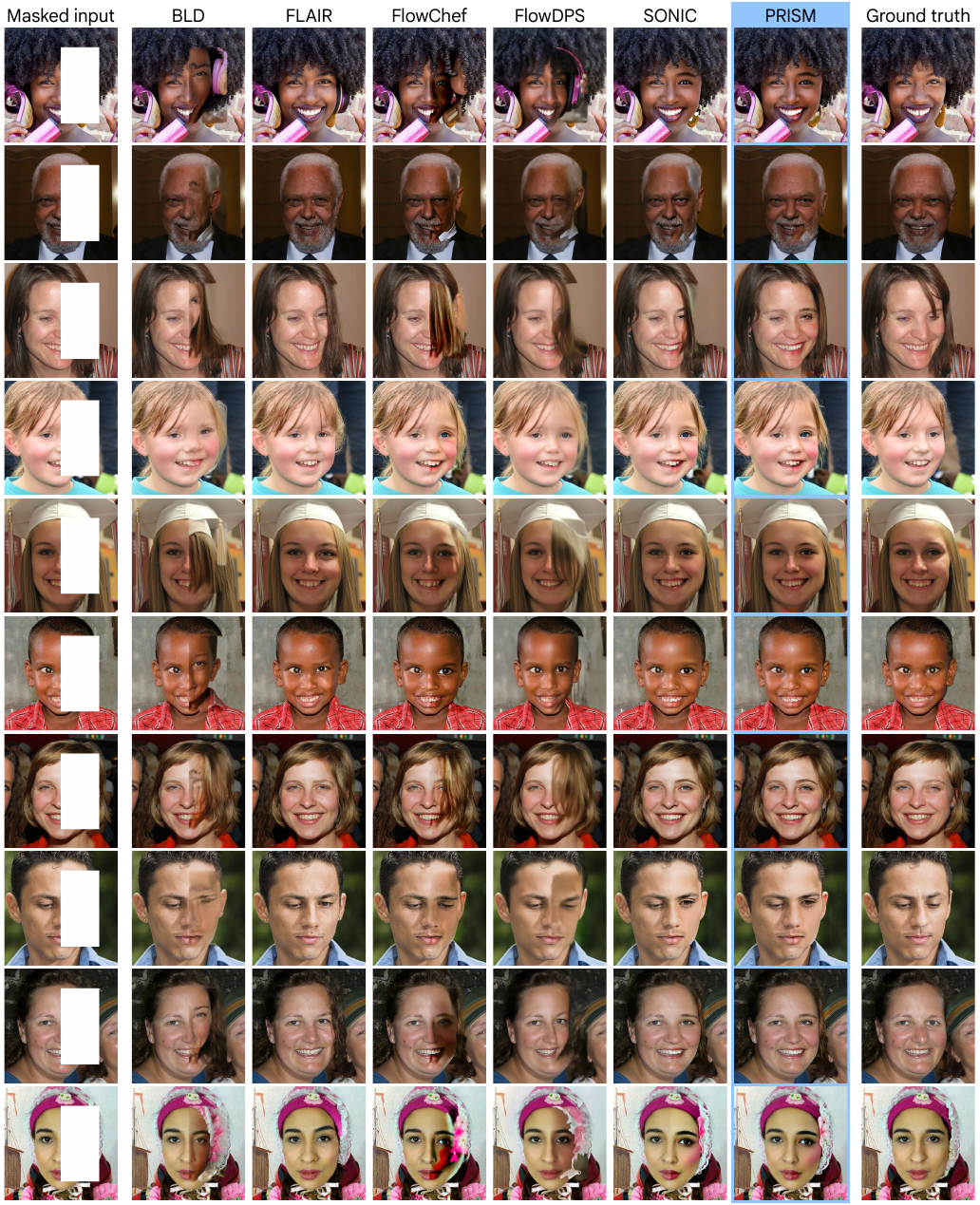}
  \caption{\textbf{Uncurated qualitative results on FFHQ.} We compare the baselines with PRISM. SONIC uses 400 optimization NFE and PRISM uses 175 NFE with the $5{\times}15\to20{\times}5$ schedule.}
  \label{fig:qualitative-ffhq}
\end{figure*}

\begin{figure*}[p]
  \centering
  \includegraphics[width=0.99\linewidth]{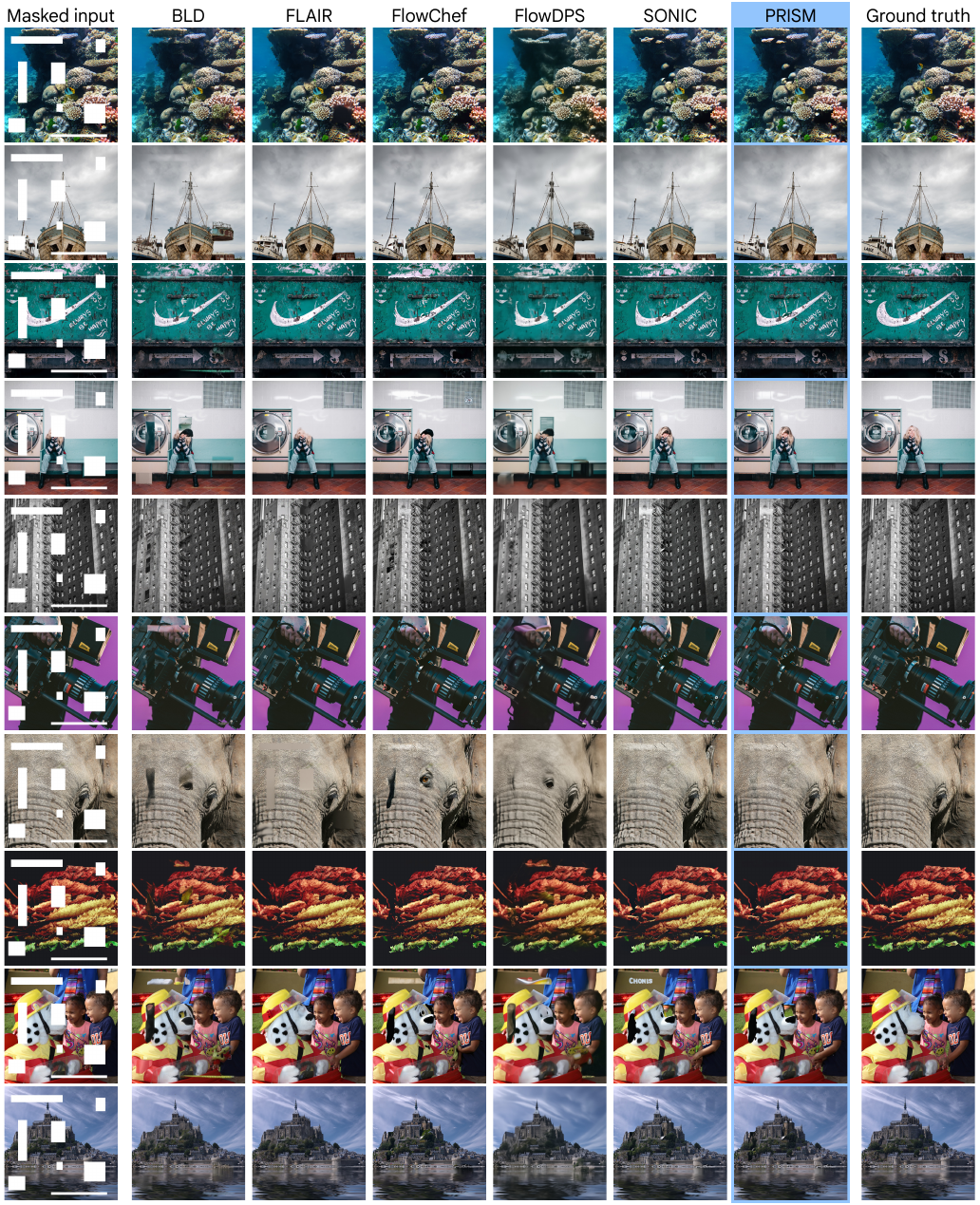}
  \caption{\textbf{Uncurated qualitative results on DIV2K.} We compare the baselines with PRISM. SONIC uses 400 optimization NFE and PRISM uses 175 NFE with the $5{\times}15\to20{\times}5$ schedule.}
  \label{fig:qualitative-div2k}
\end{figure*}

\begin{figure*}[p]
  \centering
  \includegraphics[width=0.99\linewidth]{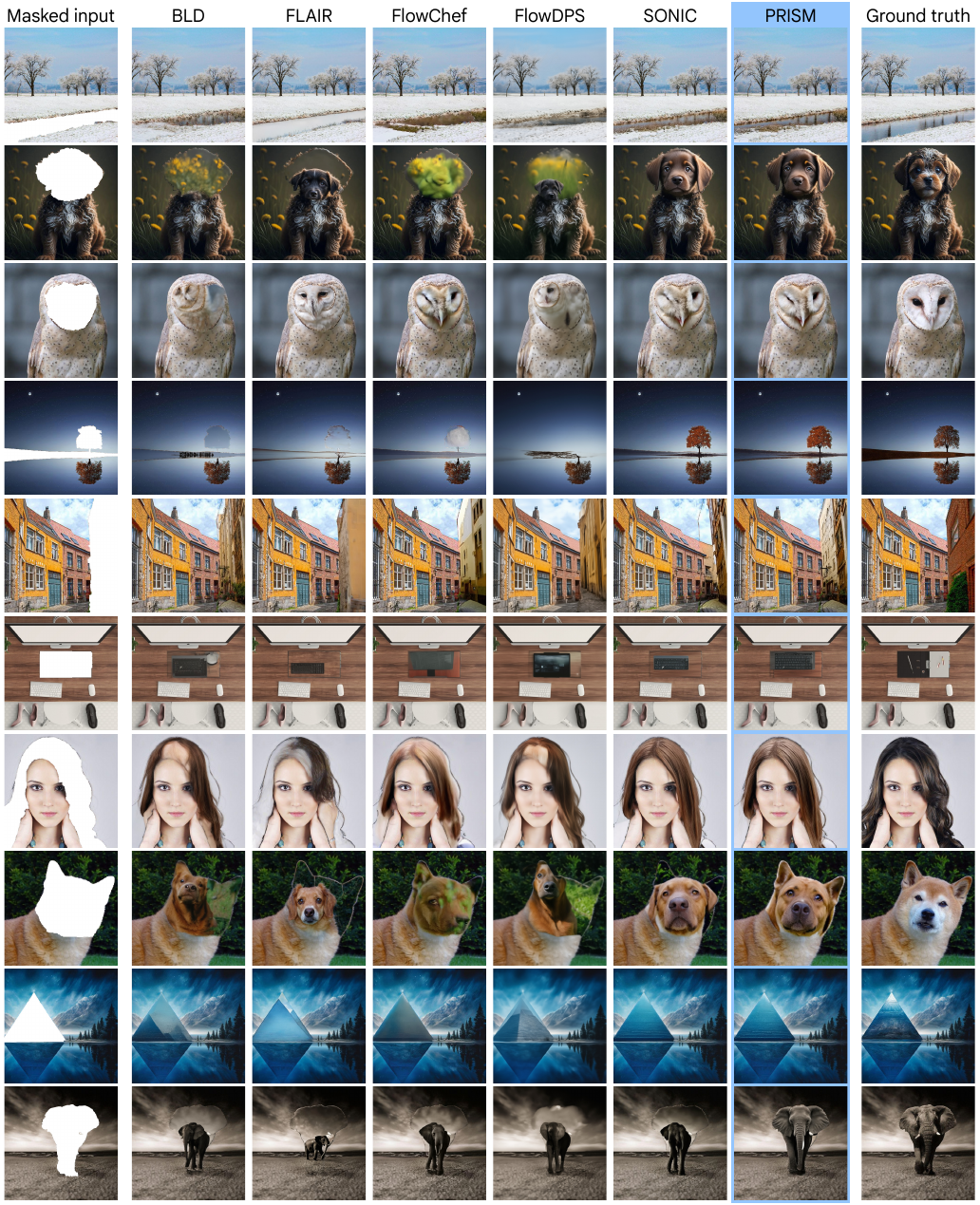}
  \caption{\textbf{Uncurated qualitative results on BrushBench.} We compare the baselines with PRISM. SONIC uses 400 optimization NFE and PRISM uses 175 NFE with the $5{\times}15\to20{\times}5$ schedule.}
  \label{fig:qualitative-brushbench}
\end{figure*}

Figs.~\ref{fig:qualitative-ffhq}--\ref{fig:qualitative-brushbench} show uncurated qualitative comparisons on FFHQ, DIV2K, and BrushBench, respectively. Each row compares the baselines of Table~\ref{tab:ffhq} (BLD, FLAIR, FlowChef, and FlowDPS) with SONIC and PRISM at their default optimization budgets of 400 and 175 NFE, alongside the masked input and the ground truth.
All methods in a row receive the same masked input and prompt.
SONIC and PRISM also use the same initial noise and final 20-step BLD pass; they differ only in how the noise is optimized.

\end{document}